\documentclass{article}

\usepackage{microtype}
\usepackage{graphicx}
\usepackage{subcaption}
\usepackage{booktabs} % for professional tables

\usepackage{hyperref}

\usepackage{amsfonts}
\usepackage{amsmath}
\usepackage{booktabs}
\usepackage{multirow}
\usepackage{float}

\usepackage{textcomp}
\usepackage{hyperref}
\usepackage{url}
\usepackage{graphicx}\usepackage{xcolor}
\usepackage{booktabs}
\usepackage{multirow}
\usepackage{wrapfig}
\usepackage{array}
\usepackage{placeins}

\newcommand{\revc}{black}

\DeclareRobustCommand{\revcolor}{\color{\revc}}
\newif\ifrevSparsCT    \revSparsCTtrue     % reply K73h (4/4)-I: sparsification incl. continuous-time baselines
\newif\ifrevGRUAug     \revGRUAugfalse     % reply 99qL (3/3): GRU-ODE-Bayes augmented step by step
\newif\ifrevControlled \revControlledfalse % reply U162 (3/3)-I: re-runs under one implementation
\newif\ifrevNativeGrid \revNativeGridfalse % reply U162 (1/3)-II: native-grid inputs, temporal coordinates
\newif\ifrevUnalignedK \revUnalignedKfalse % reply K73h (2/4)-III: unaligned comparison with published results

\usepackage{natbib}     % 作者-年份引用（很多模板会间接加载，但你显式写也可以）
\usepackage[accepted]{icml2026}

\usepackage{amsmath}
\usepackage{amssymb}
\usepackage{mathtools}
\usepackage{amsthm}
\usepackage[compact]{titlesec}
\titlespacing*{\section}{0pt}{6pt}{3pt}
\titlespacing*{\subsection}{0pt}{4pt}{2pt}
\titlespacing*{\paragraph}{0pt}{3pt}{3pt}
\usepackage[capitalize,noabbrev]{cleveref}

\theoremstyle{plain}

\theoremstyle{definition}

\theoremstyle{remark}

\usepackage[textsize=tiny]{todonotes}

\icmltitlerunning{BTS-Flow:Modeling Multimodal Sequences as Heterogeneous Observations of Continuous Latent Dynamics}
\begin{document}

\twocolumn[
  \icmltitle{BTS-Flow:Modeling Multimodal Sequences as Heterogeneous Observations of Continuous Latent Dynamics}
  
  \icmlsetsymbol{equal}{*}

  \begin{icmlauthorlist}
    \icmlauthor{Chunlei Meng}{1}
    \icmlauthor{Yiyong xiao}{1}
    \icmlauthor{Pengbin Feng}{2}
    \icmlauthor{Jacqueline J. Pang}{3}
    \icmlauthor{Zhenyu Yu}{1}
    \icmlauthor{Chih-Ting Liao}{4}
    \icmlauthor{Chun Ouyang}{1}
    \icmlauthor{Zhongxue Gan}{1}
  \end{icmlauthorlist}

  \icmlaffiliation{1}{Fudan University}
  \icmlaffiliation{2}{University of Southern California}
  \icmlaffiliation{3}{Cornell University}
  \icmlaffiliation{4}{University of New South Wales}
  
  % \icmlaffiliation{yyy}{Department of XXX, University of YYY, Location, Country}
  % \icmlaffiliation{comp}{Company Name, Location, Country}
  % \icmlaffiliation{sch}{School of ZZZ, Institute of WWW, Location, Country}

  \icmlcorrespondingauthor{clmeng23@m.fudan.edu.cn}
  % \icmlcorrespondingauthor{Firstname2 Lastname2}{clmeng23@m.fudan.edu.cn}

  % You may provide any keywords that you find helpful for describing your
  % paper; these are used to populate the "keywords" metadata in the PDF but
  % will not be shown in the document
  \icmlkeywords{Machine Learning, ICML}
  \vskip 0.3in
]

% this must go after the closing bracket ] following \twocolumn[ ...

% This command actually creates the footnote in the first column listing the
% affiliations and the copyright notice. The command takes one argument, which
% is text to display at the start of the footnote. The \icmlEqualContribution
% command is standard text for equal contribution. Remove it (just {}) if you
% do not need this facility.

% Use ONE of the following lines. DO NOT remove the command.
% If you have no special notice, KEEP empty braces:
\printAffiliationsAndNotice{}  % no special notice (required even if empty)

% Or, if applicable, use the standard equal contribution text:
% \printAffiliationsAndNotice{\icmlEqualContribution}

\begin{abstract}
Multimodal sequences involve two temporal structures that are often treated
as one: the evolution of task-relevant information over time and the
modality-dependent grids on which that information is observed. We study a
formulation in which temporally evolving multimodal evidence is represented
as heterogeneous observations of a shared latent process indexed by
chronological time. We instantiate this formulation with Behavioral-Time
Semantic Flow (BTS-Flow), a continuous time state estimation model that
propagates a latent state between observation events and revises its estimate
when new multimodal evidence becomes available. Modality specific observation
functions connect the shared latent state to distinct representation spaces,
while a decomposition into state related and private components allows
modality dependent residual information to remain outside the common
dynamics. For acoustic and visual streams, timestamp based local derivatives
provide an additional constraint that relates observed representation changes
to the pushforward of the latent velocity through the corresponding
observation functions. Language remains event valued and enters the latent
state only through observation updates. Across CMU-MOSI, CMU-MOSEI, and
CH-SIMS-v2, BTS-Flow improves standard predictive metrics over the strongest
reported baselines. More importantly, controlled changes to observation
schedules and test time temporal sparsification show lower sensitivity to the
sampling grid, while held out observation inference and velocity consistency
analyses support the temporal behavior implied by the formulation. These
results provide empirical evidence that modeling multimodal sequences as
heterogeneous observations of continuous latent dynamics is a useful
inductive principle for temporally heterogeneous multimodal learning.
\end{abstract}

\begin{figure}
    \centering
    \includegraphics[width=1\linewidth]{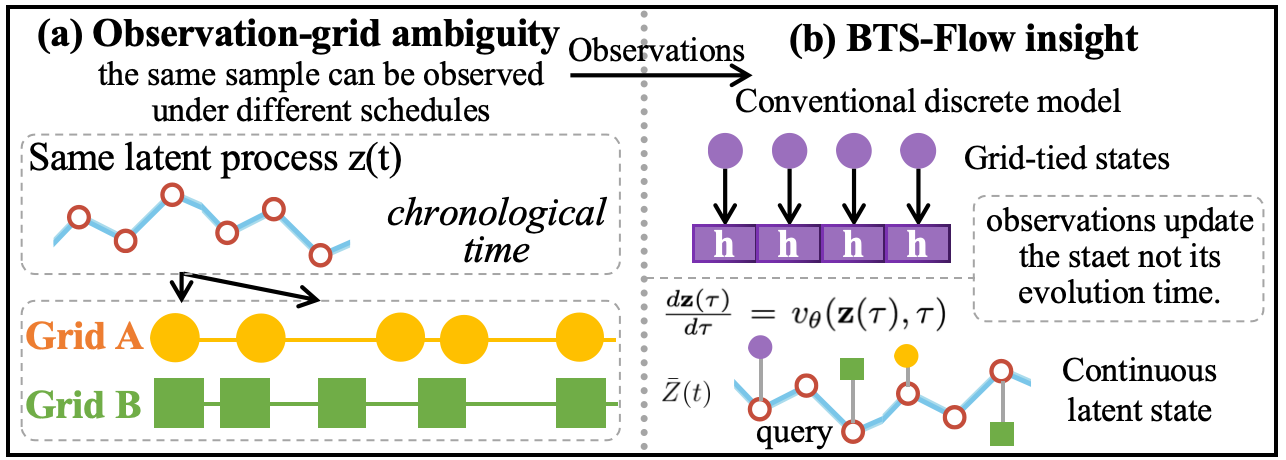}
    \caption{Temporal representation in multimodal sequences. (a) The same latent process may be observed under different modality specific sampling schedules while sharing the same transition law. (b) Discrete models construct states at observed positions, whereas our formulation defines a latent state over chronological time and updates it with multimodal observations.}
\label{fig:motivation}
\end{figure}

\section{Introduction}

Multimodal sequence learning involves two temporal structures that need not coincide: the evolution of task-relevant information and the temporal grids on which different modalities are observed. Linguistic information is naturally organized as discrete events, whereas acoustic and visual signals are repeatedly sampled through different sensing and representation mechanisms~\citep{TFN,DBR}. Their observation rates and timestamps can therefore
differ substantially across modalities~\citep{MEA,TSD,AHRA,HSL-TMM}. Most multimodal architectures nevertheless construct task representations primarily at observed sequence positions and model interactions among the resulting discrete states~\citep{EMOE}. This design is effective for many prediction tasks, but it leaves the representation between observations implicit and couples the computational trajectory to a particular temporal discretization. We ask a more basic question: should the temporal representation of a multimodal sequence be defined by the positions at which evidence is observed, or can it instead be associated with a latent process that evolves over chronological time?

Methods for unaligned and asynchronous multimodal sequences model temporal dependencies directly among observed representations using cross-modal attention, graph structures, or modality specific and modality agnostic features~\citep{MULT,MTAG}. Representation oriented approaches further separate shared and modality dependent information or organize multimodal features into structured semantic spaces~\citep{misa,confede,TSDA,DLF,MRCF}. Information theoretic and hierarchical methods instead focus on preserving and coordinating task-relevant information across modalities~\citep{MMIM,ITHP,CLCR}, while recent state space and expert based architectures improve long range temporal modeling or adapt modality contributions to individual inputs~\citep{Msamba,EMOE,PSWS,PSM-WSM}. Despite these architectural and representational differences, temporal computation remains primarily organized around observed modality states. More related work in Appendix~\ref{appendix:Related Work}.

CaReFlow~\citep{CaReFlow} introduces a different use of continuous vector fields in multimodal learning. It constructs a rectified flow that transports one modality distribution toward another before multimodal fusion. Its independent variable parameterizes progress along this cross-modal transport path. Continuous time sequence models provide another relevant line of work. Neural ODEs~\citep{neuralode}, Latent ODEs~\citep{ODE-RNN}, Neural CDEs~\citep{neuralcde}, GRU-ODE-Bayes~\citep{GRU-ODE-Bayes}, and continuous time Transformers model hidden representations
over elapsed time and provide general mechanisms for irregularly sampled or sporadically observed sequences~\citep{contiformer}.
ODE based evolution has also been applied to structured multimodal
representations~\citep{DGODE}. These developments support using continuous dynamics for sequence modeling. {ODE-RNNs~\citep{ODE-RNN} and GRU-ODE-Bayes already update a continuously propagated state at observation times, and ODEWorld~\citep{ODEWorld} supervises a latent velocity field directly through Jacobian--vector products. We build on these mechanisms and ask how to couple them when the observations come from heterogeneous modalities.} More specifically, can heterogeneous multimodal representations be interpreted as observations of a shared task-relevant process indexed by the sample's chronological time?

We examine this question through a state and observation formulation.
Let $z(t)$ denote a task-relevant latent state and let modality $m$ provide an observation $s^m(t) = G_m(z(t)) + \epsilon^m(t),$ where $G_m$ maps the shared latent state to the representation space of that modality. Each $G_m$ may describe a different observation geometry, and a modality may contain additional variation that is not explained by the shared state. If the task-relevant latent state is locally differentiable at the temporal resolution of interest, then its dynamics induce $\dot{s}^m(t)\approx J_{G_m}(z(t))\dot{z}(t).$ The shared structure therefore lies in the latent dynamics that generate state related temporal changes, rather than in equality between multimodal
representations. We treat local continuity as an empirically testable modeling hypothesis, assuming only local temporal regularity at the representation level to accommodate complex semantic transitions. Observation times specify evidence availability, whereas chronological time indexes latent-state evolution. As shown in Fig.~\ref{fig:motivation}, different observation schedules may reveal different evidence about the same temporal process and thus yield different state estimates, without requiring a different latent transition law. The representation is also available at chronological times with no direct modality observations. Thus, the central question is not whether modalities should be aligned onto a common grid, but how to estimate a latent task state from asynchronously {available} observations. 

We instantiate this formulation with Behavioral-Time Semantic Flow
(BTS-Flow), where behavioral time denotes the elapsed chronological time within a multimodal episode {and \emph{semantic} refers to the task-relevant role of the latent state}. BTS-Flow propagates a latent state estimate between observation events using a neural vector field. Here, flow refers to latent-state evolution over chronological time, rather than probability transport used in normalizing flows or flow matching. At each event, modality specific observation functions predict state related evidence from the propagated state; the discrepancy from observed evidence forms an innovation that revises the current estimate. Each modality is decomposed into state related and private components, so residual modality information need not be explained by the common temporal dynamics. For acoustic and visual streams, we estimate local representation derivatives from their timestamps and constrain these observed changes to agree with the pushforward of the shared latent velocity through the corresponding observation functions. Language enters observation updates as event valued evidence without artificial temporal derivatives. Our study makes three main contributions:
\begin{itemize}
    \item We formulate temporally heterogeneous multimodal sequence learning as estimation of a task-relevant latent process from modality dependent observations. The model separates latent-state evolution time
    from modality-specific sampling grids.

    \item We instantiate this view with BTS-Flow, which combines continuous latent propagation, modality specific observation functions, state related and private representation components, and innovation based updates for asynchronously available multimodal evidence. Building on direct first order dynamics supervision, we extend differential consistency to heterogeneous observation spaces by relating timestamp derived acoustic and visual changes to the pushforward of a shared latent velocity. {Table~\ref{tab:positioning} (Appendix~\ref{app:positioning}) compares this combination with the closest methods.}

    \item We evaluate the formulation through both downstream prediction and temporal mechanism analyses. Across five datasets, BTS-Flow achieves competitive predictive performance, while controlled changes to observation schedules, temporal sparsification, held out observation inference, and velocity consistency analyses provide complementary
    evidence {that the chronological latent-state formulation is useful}.
\end{itemize}

\begin{figure*}
    \centering
    \includegraphics[width=1\linewidth]{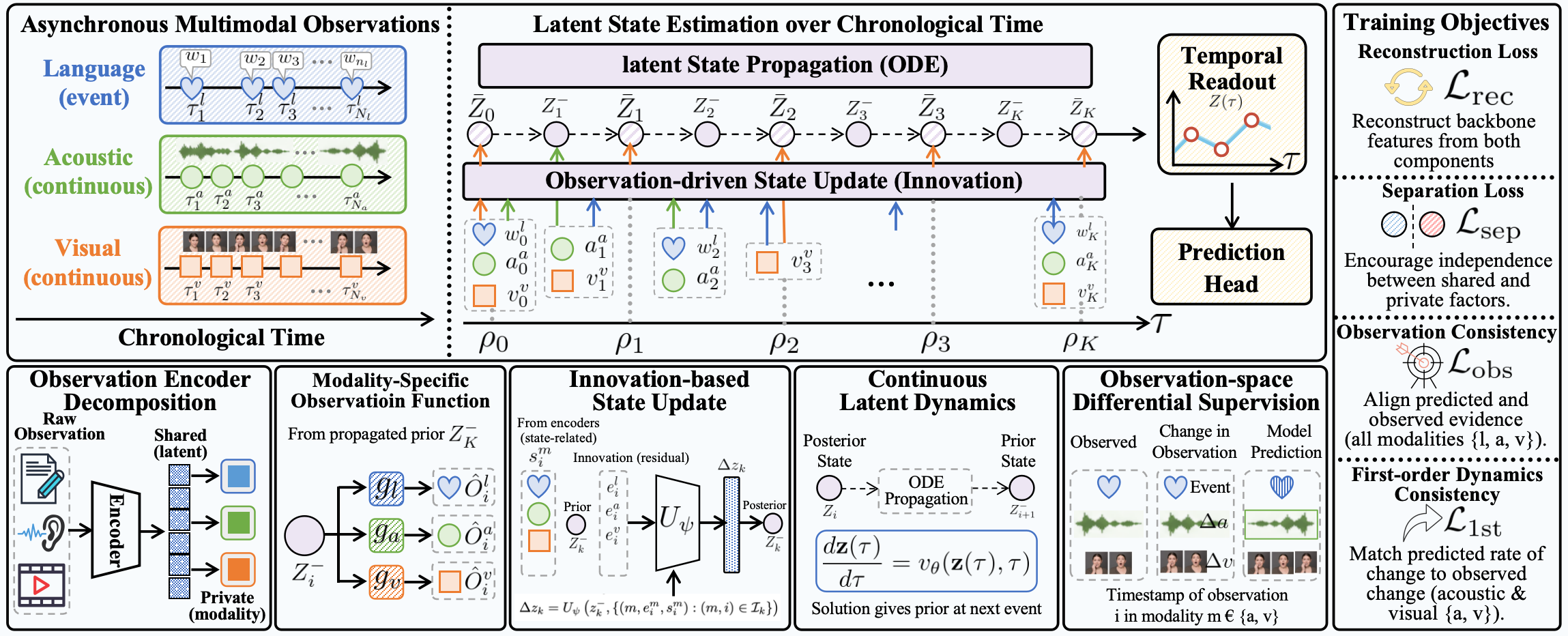}
    \caption{Overview of BTS-Flow. BTS-Flow models asynchronous linguistic, acoustic, and visual inputs as heterogeneous observations of a shared latent state defined over chronological time. Each modality is decomposed into a state-related component and a private factor; the latent state is propagated by a neural ODE between observation events and updated at event times through innovation-guided latent-state correction. Acoustic and visual observations further provide differential supervision on the learned dynamics. Training uses $\mathcal{L}_{rec}$, $\mathcal{L}_{sep}$, $\mathcal{L}_{obs}$, and $\mathcal{L}_{1st}$, and the resulting latent trajectory is used for temporal readout and prediction. Schematic event indices start at zero; the text starts at one.}
\label{fig:BTS-Flow}
\end{figure*}

\section{Method}
\label{sec:method}

\subsection{Problem Formulation}

For modality $m\in\mathcal M=\{l,a,v\}$, let $\mathcal O_m=\{(\mathbf x_i^m,t_i^m)\}_{i=1}^{N_m}$ denote its observations and timestamps. Sequence lengths and timestamps need not be shared across modalities. {Asynchrony here means that modalities are observed at modality-specific positions and rates. The shared chronological coordinate orders all observations without requiring them to coincide or presupposing independently clocked sensors.} We use the normalized chronological coordinate $\tau_i^m=\frac{t_i^m-t_0}{T_s},$ where $t_0$ denotes the temporal origin of the sample and $T_s>0$ is a single
dataset-level scale estimated from the training split and fixed for all
validation and test samples. Unlike per-sample normalization to $[0,1]$, this
transformation preserves differences in elapsed temporal rate across samples. We posit an underlying task-relevant process $\mathbf z(\tau)\in\mathbb R^{d_z}$ satisfying $\frac{d\mathbf z(\tau)}{d\tau}=v_\theta(\mathbf z(\tau),\tau),$ where the neural vector field is locally Lipschitz in $\mathbf z$, ensuring a
well-defined local solution. {We treat this process as a modeling assumption and, on the benchmarks, test its consequences rather than agreement with a true trajectory.} Modality $m$
provides a heterogeneous observation $\mathbf s^m(\tau)=G_m(\mathbf z(\tau))+\boldsymbol\epsilon^m(\tau).$ The functions $G_m$ need not share output coordinates or dimensional geometry. The continuous process $\mathbf z(\tau)$ should be distinguished from its filtered estimate $\hat{\mathbf z}(\tau)$, which is revised whenever new evidence is observed. {A modality-specific encoder $S_m$, defined in Sec.~\ref{sec:hetero_obs}, extracts the state-related observation from the encoded modality features,}
while $G_m$ predicts this observation from the latent state.
Although both operate in the same observation space,
they are optimized through complementary encoding and prediction objectives.

\subsection{Heterogeneous Observation Representation}
\label{sec:hetero_obs}

Each modality is first encoded independently $h_i^m=F_m(x_i^m),$ where $F_m$ preserves the temporal resolution of the observation stream. For acoustic and visual modalities, the features used for derivative estimation are timestamp-preserving, pre-fusion representations rather than
sequence-level pooled features. We decompose $h_i^m$ into a state-related observation $s_i^m=S_m(h_i^m)$ and a modality-private factor $p_i^m=P_m(h_i^m).$ The former is the part of the observation allowed to constrain the shared latent state, whereas the latter retains information that need not be explained by the common dynamics.

A modality decoder reconstructs the backbone representation as $\hat h_i^m=D_m(s_i^m,p_i^m),$ yielding $\mathcal{L}_{\mathrm{rec}}$. We discourage redundant coding with $\mathcal{L}_{\mathrm{sep}}$, where $S^m$ and $P^m$ collect state-related and private representations within a mini-batch.
\begin{equation}
    \mathcal{L}_{\mathrm{rec}}
    =
    \sum_{m\in\mathcal M}
    \sum_{i=1}^{N_m}
    \left\|
        \hat h_i^m-h_i^m
    \right\|_2^2,
\qquad
     \mathcal{L}_{\mathrm{sep}}
    =
    \sum_{m\in\mathcal M}
    \left\|
        \operatorname{Cov}(S^m,P^m)
    \right\|_F^2.
\end{equation}

{The private factor enters only the decoder $D_m$ and never reaches state initialization, observation updates, the latent dynamics or the task head, so $\mathcal L_{\mathrm{task}}$ (Sec.~\ref{sec:objective}) is the main term that keeps $s_i^m$ informative. No term formally excludes collapse: $\mathcal L_{\mathrm{sep}}$ penalizes cross-branch covariance but does not enforce variance within the state branch. We therefore treat the factorization as an architectural inductive bias, not an identifiable decomposition. Linear probes on the frozen branches reach $86.8\%$ (state) and $78.5\%$ (private) Acc-2 on CMU-MOSI (Appendix~\ref{app:probe}).}

The observation functions $G_m$ relate the continuous latent state to the
corresponding state-related observation spaces. Let $k(i,m)$ index the global event at timestamp $\tau_i^m$. At each observed timestamp, we impose a posterior observation-consistency objective: 
\begin{equation}
    \mathcal{L}_{\mathrm{obs}}
    =
    \sum_{m\in\mathcal M}
    \sum_i
    \left\|
        G_m(\bar z_{k(i,m)})
        -
        \operatorname{sg}(s_i^m)
    \right\|_2^2,
    \label{eq:observation_loss}
\end{equation}
where $\bar z_{k(i,m)}$ denotes the posterior state estimate at the corresponding timestamp and $\operatorname{sg}$ denotes stop-gradient. This objective encourages the evidence-assimilated state estimate to remain compatible with the state-related observation.

\subsection{Continuous State Propagation and Asynchronous Observation Update}

Let $\rho_1<\rho_2<\cdots<\rho_K$ denote the ordered union of timestamps from all modalities, with simultaneous observations grouped at the same $\rho_k$. Let $\mathcal I_k$ be the set of
observations arriving at that timestamp. At the first observation time, the initial state is inferred from the available state-related observations $\bar z_1=I_\phi\left(\left\{(m,s_i^m):(m,i)\in\mathcal I_1\right\}\right),$ where $I_\phi$ is permutation invariant with respect to simultaneously available modalities.

For $k>1$, suppose $\bar z_{k-1}$ is the state estimate after processing all
observations at $\rho_{k-1}$. Before receiving new evidence, BTS-Flow
propagates this estimate through the latent dynamics:
\begin{equation}
    z_k^-
    =
    \Phi_\theta
    \left(
        \bar z_{k-1};
        \rho_{k-1},\rho_k
    \right)
    =
    \bar z_{k-1}
    +
    \int_{\rho_{k-1}}^{\rho_k}
        v_\theta(\hat z(\tau),\tau)d\tau ,
    \label{eq:state_propagation}
\end{equation}
where $\Phi_\theta$ is evaluated using a numerical ODE solver. The prior state predicts the state-related observation expected in modality $m$ $\hat s_i^m=G_m(z_k^-), (m,i)\in\mathcal I_k.$

We define the corresponding innovation as $e_i^m=s_i^m-\hat s_i^m.$ The simultaneously arriving innovations are mapped back to the latent state through: 
\begin{equation}
    \Delta z_k
    =
    U_\psi
    \left(
        z_k^-,
        \left\{
            (m,e_i^m,s_i^m):
            (m,i)\in\mathcal I_k
        \right\}
    \right),
    \label{eq:update}
\end{equation}
where $U_\psi$ is a modality-aware permutation-invariant set function. The
posterior state estimate is $\bar z_k=z_k^-+\Delta z_k.$ State propagation models latent evolution over elapsed time, while posterior correction revises the estimate using new evidence. A discrete correction of the estimate is therefore not interpreted as a discontinuity of the underlying latent process.

Linguistic observations enter the same update mechanism at their timestamps through $s_i^l$ and its innovation, without dense temporal interpolation. The model can also evaluate the state at an unobserved query time
$\tau^\star\in(\rho_k,\rho_{k+1})$, $\hat z(\tau^\star)=\Phi_\theta\left(\bar z_k;\rho_k,\tau^\star\right).$

\subsection{Direct First-Order Observation Supervision}

Task and zeroth-order observation supervision constrain the represented state
but only indirectly constrain its evolution between observations. We therefore
derive an additional constraint from local temporal changes in continuously
sampled modalities. {ODEWorld~\citep{ODEWorld} supervises the velocity of one encoded latent trajectory through the Jacobian of its dynamics encoder. BTS-Flow instead imposes the constraint in each modality's observation space through the Jacobian of $G_m$, which lets modalities with different coordinates and dimensions constrain one shared velocity field.}

\paragraph{Timestamp-aware derivative estimation.}
For $m\in\{a,v\}$, consider a timestamp-preserving feature $h_i^m$ and a local
neighborhood $\mathcal W_i^m$. We approximate the local feature trajectory by
an $R$-th order polynomial $h^m(\tau)\approx\sum_{r=0}^{R}\beta_{i,r}^m(\tau-\tau_i^m)^r.$ The coefficients are obtained using the actual timestamps:
\begin{equation}
    \left\{
        \beta_{i,r}^{m*}
    \right\}_{r=0}^{R}
    =
    \arg\min_{\{\beta_{i,r}^{m}\}}
    \sum_{j\in\mathcal W_i^m}
        \left\|
            h_j^m
            -
            \sum_{r=0}^{R}
            \beta_{i,r}^{m}
            (\tau_j^m-\tau_i^m)^r
        \right\|_2^2.
    \label{eq:local_polynomial}
\end{equation}
The estimated local derivative is $\dot h_i^m=\beta_{i,1}^{m*}.$ Because the actual temporal offsets enter
Eq.~\ref{eq:local_polynomial}, the estimator remains defined for nonuniform observation intervals.

To reduce the influence of poorly determined local derivatives, we compute
the fitting residual
\begin{equation}
    \varepsilon_i^m
    =
    \frac{1}{|\mathcal W_i^m|}
    \sum_{j\in\mathcal W_i^m}
    \left\|
        h_j^m
        -
        \sum_{r=0}^{R}
        \beta_{i,r}^{m*}
        (\tau_j^m-\tau_i^m)^r
    \right\|_2^2,
    \qquad
     \xi_i^m
    =
    \exp(-\kappa\varepsilon_i^m).
\end{equation}

We weight each derivative target by its local fitting quality.

\paragraph{Observed first-order change.}

The state-related observation is $s_i^m=S_m(h_i^m).$ Its local temporal derivative follows from the chain rule:
\begin{equation}
    u_i^m
    =
    J_{S_m}(h_i^m)\dot h_i^m
    \approx
    \left.\frac{d s^m(\tau)}{d\tau}\right|_{\tau=\tau_i^m}.
    \label{eq:observed_change}
\end{equation}
We evaluate Eq.~\ref{eq:observed_change} using a Jacobian--vector product
without explicitly materializing $J_{S_m}$.

\paragraph{Dynamics-induced first-order change.}

The observation model provides a second expression for temporal change. Differentiating $G_m(z(\tau))$ yields
\begin{equation}
    \frac{dG_m(z(\tau))}{d\tau}
    =
    J_{G_m}(z(\tau))
    v_\theta(z(\tau),\tau).
    \label{eq:dynamics_change}
\end{equation}
Eq.~\ref{eq:dynamics_change} works without enforcing a shared representation space across modalities. Their observation spaces may differ through $G_m$, only the latent process explaining their changes is shared. 

% 修正后的公式与动力学自洽推导
To align latent drift with observed changes, we evaluate $v_\theta$ at the prior state $z_{k(i,m)}^-$ before the observation update, for events after initialization ($k(i,m)>1$):
\begin{equation}
\mathcal{L}_{1st} = \sum_{m \in \{a, v\}} \sum_{\substack{1\le i\le N_m\\k(i,m)>1}} \xi_{i}^{m} \left\| J_{G_m}\left(z_{k(i,m)}^-\right) v_\theta\left(z_{k(i,m)}^-, \tau_i^m\right) - \operatorname{sg}(u_i^m) \right\|_2^2
\label{eq:corrected_l1st}
\end{equation}
{Language is excluded from $\mathcal L_{\mathrm{1st}}$ because differentiating the contextual embeddings of discrete word tokens would conflate changes in lexical content with temporal change.}

\subsection{Learning Objective and Downstream Readout}
\label{sec:objective}

The complete training objective is
\begin{equation}
    \mathcal{L}
    =
    \mathcal{L}_{\mathrm{task}}
    +
    \lambda_{\mathrm{rec}}\mathcal{L}_{\mathrm{rec}}
    +
    \lambda_{\mathrm{sep}}\mathcal{L}_{\mathrm{sep}}
    +
    \lambda_{\mathrm{obs}}\mathcal{L}_{\mathrm{obs}}
    +
    \lambda_{\mathrm{1st}}\mathcal{L}_{\mathrm{1st}}.
    \label{eq:total_loss}
\end{equation}

$\mathcal{L}_{\mathrm{task}}$ makes the estimated trajectory informative for
the downstream prediction. For a sequence-level downstream task, a task-specific readout
$\mathcal R$ operates on the estimated state trajectory $\hat y=C_{\mathrm{task}}\left(\mathcal R(
\{\bar z_k,\rho_k\}_{k=1}^{K})\right).$ $\mathcal R$ may be instantiated by the final state or a lightweight temporal pooling operator depending on the downstream protocol. For time-resolved
prediction, the same head can be evaluated directly at a query time $\hat y(\tau^\star)=C_{\mathrm{task}}\left(\hat z(\tau^\star)\right).$

\begin{table*}[t]
\centering
\caption{Comparison with existing SOTA. $\dagger$ indicates that the baseline results are from the CaReFlow report~\citep{CaReFlow}; these serve as standard benchmark references and are not used for significance claims.Seed-matched re-runs under one implementation are in Appendix~\ref{app:controlled}. $\uparrow$ and $\downarrow$ indicate that higher and lower values are better, respectively.}
\label{tab:main_results}
\setlength{\tabcolsep}{1.5pt}
\renewcommand{\arraystretch}{0.9}
\resizebox{\textwidth}{!}{
\begin{tabular}{l|ccccc|ccccc|ccccc}
\toprule

\multirow{2}{*}{Model}
&
\multicolumn{5}{c|}{CMU-MOSI}
&
\multicolumn{5}{c|}{CMU-MOSEI}
&
\multicolumn{5}{c}{CH-SIMS-v2}
\\

&
Acc-7$\uparrow$
& Acc-2$\uparrow$
& F1$\uparrow$
& MAE$\downarrow$
& Corr$\uparrow$

&
Acc-7$\uparrow$
& Acc-2$\uparrow$
& F1$\uparrow$
& MAE$\downarrow$
& Corr$\uparrow$

&
Acc-5$\uparrow$
& Acc-2$\uparrow$
& F1$\uparrow$
& MAE$\downarrow$
& Corr$\uparrow$
\\

\midrule
\midrule

MISA
& 41.27 & 82.07 & 82.43 & 0.786 & 0.746
& 51.43 & 82.03 & 82.13 & 0.594 & 0.724
& 47.5 & 78.2 & 78.3 & 0.342 & 0.671
\\

Self-MM$^\dagger$
& 45.8 & 84.9 & 84.8 & 0.731 & 0.785
& 53.0 & 85.2 & 85.2 & 0.540 & 0.763
& 53.5 & 78.7 & 78.6 & 0.315 & 0.691
\\

DMD
& 44.9 & 84.3 & 84.3 & 0.726 & 0.788
& 52.8 & 84.6 & 84.6 & 0.538 & 0.768
& 47.7 & 78.2 & 78.3 & 0.335 & 0.686
\\

EMOE
& 45.2 & 84.8 & 84.8 & 0.723 & 0.790
& 52.5 & 85.0 & 85.0 & 0.542 & 0.760
& 47.9 & 79.1 & 78.7 & 0.332 & 0.694
\\

MAG-B.
& 43.69 & 84.43 & 84.66 & 0.727 & 0.782
& 52.67 & 84.42 & 84.71 & 0.544 & 0.756
& 49.2 & 77.1 & 77.1 & 0.346 & 0.641
\\

AtCAF$^\dagger$
& 46.5 & 88.6 & 88.5 & 0.650 & 0.831
& 55.9 & 87.0 & 86.8 & 0.508 & 0.785
& -- & -- & -- & -- & --
\\

ITHP$^\dagger$
& 47.7 & 88.5 & 88.5 & 0.663 & 0.856
& 52.2 & 87.1 & 87.1 & 0.550 & 0.792
& -- & -- & -- & -- & --
\\

DLF$^\dagger$
& 49.4 & 88.7 & 88.6 & 0.669 & 0.856
& 55.0 & 87.5 & 87.4 & 0.515 & 0.774
& 47.5 & 78.1 & 77.9 & 0.346 & 0.683
\\

CLCR
& 49.6 & 88.1 & 87.99 & 0.678 & 0.821
& 55.9 & 87.9 & 88.0 & 0.511 & 0.792
& 48.6 & 79.6 & 78.6 & 0.334 & 0.695
\\

MMIM
& 46.65 & 86.7 & 85.98 & 0.704 & 0.806
& 54.26 & 86.1 & 85.97 & 0.528 & 0.775
& 50.5 & 77.8 & 77.8 & 0.339 & 0.641
\\

DEVA$^\dagger$
& 46.3 & 86.3 & 86.3 & 0.730 & 0.787
& 52.3 & 86.1 & 86.2 & 0.541 & 0.769
& 48.3 & 79.6 & 79.1 & 0.329 & 0.697
\\

KuDA$^\dagger$
& -- & -- & -- & -- & --
& -- & -- & -- & -- & --
& 53.1 & 80.2 & 80.1 & 0.289 & 0.741
\\

CaReFlow$^\dagger$
& 50.6
& 89.8
& 89.7
& 0.616
& 0.858

& 55.7
& 87.9
& 88.0
& 0.504
& 0.799

& 57.9
& 82.9
& 82.9
& 0.277
& 0.745
\\

\midrule
\midrule

\textbf{BTS-Flow}
&51.8
&90.4
&90.3
&0.604
&0.866

&56.2
&88.4
&88.5
&0.496
&0.808

&59.2
&83.8
&83.7
&0.269
&0.756
\\
&{\scriptsize$\pm$0.18}
&{\scriptsize$\pm$0.14}
&{\scriptsize$\pm$0.15}
&{\scriptsize$\pm$0.005}
&{\scriptsize$\pm$0.004}
&{\scriptsize$\pm$0.11}
&{\scriptsize$\pm$0.08}
&{\scriptsize$\pm$0.09}
&{\scriptsize$\pm$0.003}
&{\scriptsize$\pm$0.003}
&{\scriptsize$\pm$0.20}
&{\scriptsize$\pm$0.14}
&{\scriptsize$\pm$0.15}
&{\scriptsize$\pm$0.004}
&{\scriptsize$\pm$0.005}
\\
\bottomrule
\end{tabular}
}
\end{table*}

\section{Experiments}
\label{sec:experiments}
% =========================================================
\subsection{Experimental Setup}
% =========================================================

\textbf{Benchmarks.} We evaluate BTS-Flow on five multimodal benchmarks: CMU-MOSI~\citep{Cmu-mosi}, CMU-MOSEI~\citep{Cmu-mosei}, and CH-SIMS-v2~\citep{CH-SIMS} for Multimodal Sentiment Analysis, UR-FUNNY~\citep{URFUNNY} for Humor Detection, and MUStARD~\citep{MUStARD} for Sarcasm Detection. These tasks involve evolving affective or conversational states, making them suitable for evaluating whether latent trajectories capture temporally distributed multimodal evidence. {\textbf{Input protocol and timestamps.} For CMU-MOSI and CMU-MOSEI, Table~\ref{tab:main_results} follows the word-aligned feature protocol adopted by CaReFlow. Forced alignment of the manually checked transcripts gives each word $j$ a speech interval $[t_j^{\mathrm{start}},t_j^{\mathrm{end}}]$. The linguistic event is timestamped at $t_j^l=t_j^{\mathrm{end}}$ rather than by token index, and the acoustic and visual frame features within the interval are aggregated into word-level representations (frame rates in Appendix~\ref{app:implementation}). Table~\ref{tab:main_results} therefore evaluates the formulation on a word-level grid shared by the three modalities, not on naturally asynchronous acquisition. The grid-perturbation and sparsification analyses change the acoustic and visual schedules at test time while keeping the linguistic events fixed.}\ifrevNativeGrid{} {Appendix~\ref{app:native_grid} compares BTS-Flow with CaReFlow on native-grid acoustic and visual streams.}\fi\ifrevUnalignedK{} {Appendix~\ref{app:unaligned_k} compares methods on unaligned inputs.}\fi{} \textbf{Comparison protocol.} Published results are retained only when their data and feature protocols match ours and are used as descriptive reference points without significance claims. Continuous-time baselines are reimplemented under matched unimodal inputs, latent dimensionality, prediction head, data splits, and tuning budget, with five-seed mean$\pm$standard deviation reported for controlled comparisons. All hyperparameters are selected on the validation set only. \textbf{Implementation.} Controlled comparisons use a two-layer MLP predictor. BTS-Flow uses $d_z=128$, rescales timestamps by a single training-set time scale shared across samples, and employs RK4 for latent-state propagation. Acoustic and visual derivatives are estimated by timestamp-aware second-order local polynomial regression. We optimize with AdamW. Full metrics and implementation details are provided in Appendix~\ref{app:implementation}.

\begin{figure*}
    \centering
    \includegraphics[width=1\linewidth]{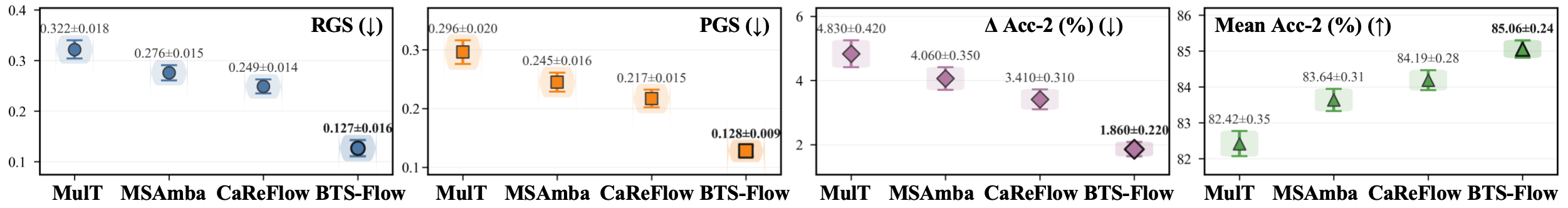}
    \caption{Observation-grid sensitivity on MOSI under matched budget and temporal coverage. RGS and PGS measure representation and prediction sensitivity, respectively (Appendix~\ref{app:diagnostic_metrics}). Lower RGS, PGS, and $\Delta$Acc-2 indicate greater robustness, higher Mean Acc-2 better performance.}
    \label{fig:grid_sensitivity}
\end{figure*}

% =========================================================
\subsection{Comparison with State-of-the-Art Methods}
% =========================================================

Table~\ref{tab:main_results} compares BTS-Flow with representative state-of-the-art multimodal methods on CMU-MOSI, CMU-MOSEI, and CH-SIMS-v2. BTS-Flow performs best across reported metrics on all three benchmarks. Relative to the strongest flow-based baseline CaReFlow, it gains 1.2 Acc-7 and 0.6 Acc-2/F1 points on CMU-MOSI; 0.5 points in Acc-7, Acc-2, and F1 on CMU-MOSEI; and 1.3 Acc-5, 0.9 Acc-2, and 0.8 F1 points on CH-SIMS-v2, with lower MAE and higher Corr on each dataset. These results suggest gains beyond binary classification, extending to finer-grained prediction and continuous-valued evaluation. {Secs.~\ref{sec:Observation-grid Sensitivity}--\ref{sec:mechanism_analysis} test the chronological state formulation more directly than these task-level gains.}

Following the CaReFlow~\citep{CaReFlow} protocol, we further evaluate BTS-Flow on Multimodal Humor Detection (MHD) with UR-FUNNY~\citep{URFUNNY} and Multimodal Sarcasm Detection (MSD) with MUStARD~\citep{MUStARD}. Their context--punchline sequences contain linguistic, acoustic, and visual observations, testing transfer across downstream targets. In Table~\ref{tab:mhd_msd}, BTS-Flow achieves 76.66\% and 83.06\% accuracy, respectively, exceeding CaReFlow by 0.91 and 0.71 points. The same state propagation and asynchronous observation-update mechanism can model progression from context to punchline without task-specific changes to the core formulation.

\begin{table}[t]
\centering
\small
\caption{Results on MHD and MSD Tasks.}
\label{tab:mhd_msd}
\setlength{\tabcolsep}{6.0pt}
\renewcommand{\arraystretch}{1.05}
\begin{tabular}{l c | l c}
\toprule
\multicolumn{2}{c|}{UR-FUNNY (Acc. \%)}
& \multicolumn{2}{c}{MUStARD (Acc. \%)}
\\
\midrule
MulT&66.65&ITHP&75.30\\
DMD&68.70&MIL&76.30\\
Self-MM&68.77&MAG-XLNet&76.47\\
MMIM&69.53&MuLOT&76.82\\
DMD+SuCI&70.84&MCL&77.94\\
AtCAF&72.13&MGCL&77.94\\
MuLOT&73.97&MO-Sarcation&79.71\\
CaReFlow&75.75&CaReFlow&82.35\\
\midrule
\textbf{BTS-Flow}&\textbf{76.66}
&\textbf{BTS-Flow}&\textbf{83.06}\\
\bottomrule
\end{tabular}
\end{table}

\begin{table}[t]
\centering
\small
\caption{Ablation Studies of BTS-Flow.}
\label{tab:ablation}
\setlength{\tabcolsep}{5.0pt}
\renewcommand{\arraystretch}{1.05}
\begin{tabular}{l|cc|cc}
\toprule
\multirow{2}{*}{Variant}
& \multicolumn{2}{c|}{CMU-MOSI}
& \multicolumn{2}{c}{CH-SIMS-v2}
\\
&Acc-2(\%)&MAE$\downarrow$
&Acc-2(\%)&MAE$\downarrow$
\\
\midrule
\textbf{BTS-Flow}&\textbf{90.4}&\textbf{0.604}
&\textbf{83.8}&\textbf{0.269}
\\
\midrule
\multicolumn{5}{c}{\textit{\textbf{Continuous-Time State Representation}}}
\\
\midrule
Discrete-trans.&89.7&0.617&82.9&0.280\\
Sequence&89.8&0.615&83.0&0.279\\
Per-[0,1]&90.0&0.611&83.3&0.275\\
\midrule
\multicolumn{5}{c}{\textit{\textbf{Heterogeneous Observation Modeling}}}
\\
\midrule
Across-Modal&89.9&0.612&83.2&0.277\\
\textit{w/o} Pri-Factor&90.1&0.608&83.5&0.273\\
\textit{w/o} Innovation&89.6&0.619&82.8&0.281\\
Dense-IL&89.9&0.612&83.2&0.276\\
\midrule
\multicolumn{5}{c}{\textit{\textbf{Observation-Space Supervision}}}
\\
\midrule
\textit{w/o} $\mathcal{L}_{obs}$&89.8&0.614&83.1&0.278\\
\textit{w/o} $\mathcal{L}_{1st}$&90.1&0.609&83.4&0.274\\
Finite-d.&90.2&0.606&83.6&0.272\\
\bottomrule
\end{tabular}
\end{table}

% =========================================================
\subsection{Ablation Studies}
% =========================================================
\label{sec:grid_sensitivity}

\textbf{Continuous-Time State Representation.} The first group in Table~\ref{tab:ablation} compares chronological time with discrete sequence positions. Replacing ODE propagation with a parameter-matched discrete transition (Discrete-trans.) reduces Acc-2 from $90.4/83.8$ to $89.7/82.9$ and increases MAE from $0.604/0.269$ to $0.617/0.280$ on CMU-MOSI/CH-SIMS-v2. Sequence indices (Sequence) also degrade Acc-2/MAE ($89.8/0.615$ and $83.0/0.279$, respectively), showing that observation order alone is insufficient. Per-sample $[0,1]$ normalization (Per-[0,1]) retains relative within-sequence timing and outperforms sequence indices but underperforms the shared chronological scale. Together, these results support continuous propagation and preservation of elapsed-time information across samples. \textbf{Heterogeneous observation modeling.} Using a shared observation function across modalities (Across-Modal) reduces Acc-2 by $0.5/0.6$ points on CMU-MOSI/CH-SIMS-v2, supporting modality-specific $G_m$. Removing the private factor (\textit{w/o} Pri-Factor) causes a smaller degradation ($0.3/0.3$ points), whereas removing the innovation update (\textit{w/o} Innovation) yields the largest drop in this group ($0.8/1.0$ points) together with the highest MAE. This contrast indicates that modality-specific residual information is useful, but explicit state revision from new evidence is more important to the estimation process. Dense Interpolation of Linguistic representations (Dense-IL) also degrades performance, supporting the treatment of language as event-valued
observations. \textbf{Observation-Space Supervision.} The third group tests constraints connecting latent dynamics with modality observations. Removing $\mathcal L_{\mathrm{obs}}$ reduces Acc-2 to $89.8/83.1$ and increases MAE to $0.614/0.278$ on CMU-MOSI/CH-SIMS-v2, demonstrating the importance of zeroth-order observation consistency. Removing $\mathcal L_{\mathrm{1st}}$ causes smaller but consistent degradation ($90.1/0.609$ and $83.4/0.274$), indicating complementary supervision for the learned dynamics. Replacing the timestamp-aware local polynomial estimator with finite differences (Finite-d.) yields $90.2/0.606$ and $83.6/0.272$. The smaller effect on task metrics is expected because first-order supervision primarily constrains temporal behavior, evaluated more directly in Sec.~\ref{sec:mechanism_analysis}. {Removing $\mathcal L_{\mathrm{1st}}$ raises RGS from $0.127$ to $0.166$ (Table~\ref{tab:hyper}).}\ifrevGRUAug{} {Adding the heterogeneous observation model, innovation correction and auxiliary objectives to GRU-ODE-Bayes raises its CMU-MOSI Acc-2 from $87.6$ to $89.8$, which remains $0.6$ points below BTS-Flow (Appendix~\ref{app:gru_aug}).}\fi

\subsection{Observation-grid Sensitivity}
\label{sec:Observation-grid Sensitivity}
As shown in Fig.~\ref{fig:grid_sensitivity}, a continuous latent representation should preserve similar latent trajectories when the observation schedule changes but the underlying temporal coverage remains comparable. BTS-Flow reduces RGS from $0.249$ to $0.127$ and PGS from $0.217$ to $0.128$ relative to CaReFlow, while reducing the cross-grid Acc-2 range from $3.41$ to $1.86$ points. Mean Acc-2 simultaneously increases from $84.19$ to $85.06$, indicating that lower grid sensitivity is not obtained by collapsing predictions to a uniformly conservative solution. Because different schedules may expose genuinely different evidence, these metrics are interpreted as sensitivity rather than a requirement of exact invariance.

% =========================================================
\subsection{Robustness to Temporal Observation Sparsification}
% =========================================================
\label{sec:sampling_robustness}

\begin{figure*}
    \centering
    \includegraphics[width=1\linewidth]{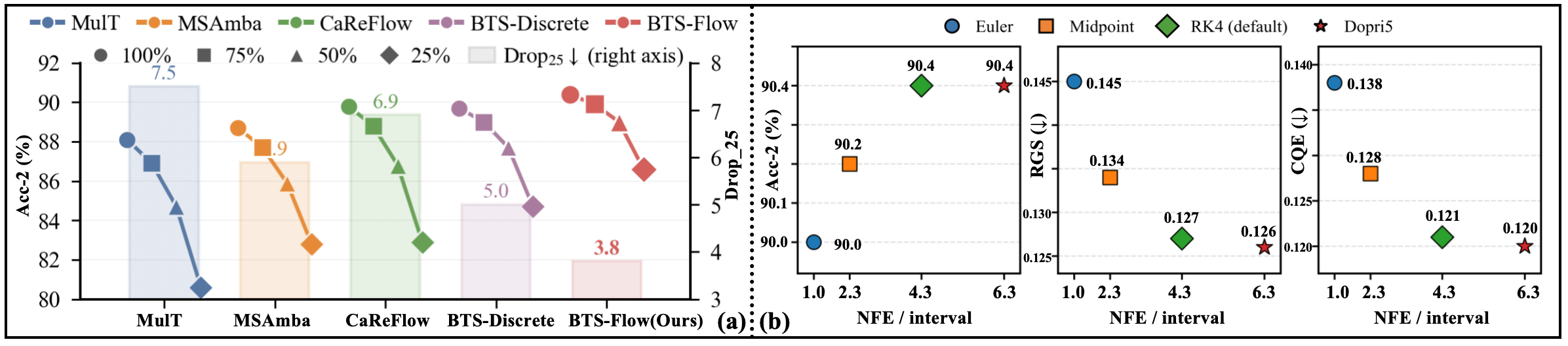}
    \caption{(a) Acc-2 (\%) on CMU-MOSI under test-time sparsification of acoustic and visual observations. All models are trained with the full observation rate and evaluated without retraining. $\mathrm{Drop}_{25}$ denotes the absolute Acc-2 decrease from $100\%$ to $25\%$ observation rate. Lower $\mathrm{Drop}_{25}$ indicates greater robustness. (b) Inference-time solver sensitivity on CMU-MOSI. NFE/interval denotes the average number of vector-field evaluations per latent-state propagation interval.}
    \label{fig:sampling_robustness+Solver}
\end{figure*}

We reduce acoustic and visual observation density to $\{100\%,75\%,50\%,25\%\}$ at test time while preserving temporal coverage. All models are trained only with full observations, and all baselines are evaluated without retraining or schedule-specific adaptation. In Fig.~\ref{fig:sampling_robustness+Solver}(a), BTS-Flow loses $3.8$ Acc-2 points from full to $25\%$ density, versus $6.9$ for CaReFlow and $7.5$ for MulT. Its widening margin over CaReFlow suggests that the advantage extends beyond the standard sampling grid. BTS-Discrete isolates state-estimation structure from continuous propagation. Its gap to BTS-Flow grows from $0.7$ points at full density to $1.9$ at $25\%$, while BTS-Discrete increasingly outperforms CaReFlow as observations are removed. These results suggest complementary effects: heterogeneous innovation-based estimation improves assimilation of sparse evidence, whereas continuous propagation becomes more valuable as inter-observation intervals grow. {Because MulT and CaReFlow do not consume observation timestamps, this comparison measures task-level robustness to input removal rather than isolating timestamp-aware modeling.}\ifrevSparsCT{} {Under the same masks, Latent ODE, GRU-ODE-Bayes and Neural CDE lose $6.6$, $5.4$ and $5.3$ points. At $25\%$ density, BTS-Flow exceeds Neural CDE by $2.4$ points and GRU-ODE-Bayes by $3.0$ points (Appendix~\ref{app:sparsification_ct}).}\fi

% =========================================================
\subsection{Continuous-Time Mechanism Analysis}
% =========================================================
\label{sec:mechanism_analysis}

Standard task metrics do not directly assess whether between-observation trajectories remain meaningful or local dynamics agree with observed temporal changes. We therefore examine held-out state inference, observation-space velocity consistency, and innovation-conditioned state revision on CMU-MOSI.

\paragraph{Held-out intermediate-observation inference.}
We remove interior acoustic and visual observations before temporal
contextualization and query the latent state at their original timestamps.
The removed observations serve only as evaluation targets, and modality
representations are standardized using training-set statistics. We define
Continuous Query Error (CQE) as
\begin{equation}
\mathrm{CQE}
=
\frac{1}{|\mathcal M_c|}
\sum_{m\in\mathcal M_c}
\frac{1}{|\mathcal Q_m|}
\sum_{q\in\mathcal Q_m}
\left\|
G_m(\hat z_{-q}(\tau_q))-s_q^m
\right\|_2^2 ,
\end{equation}
where $\mathcal M_c=\{a,v\}$, $\mathcal Q_m$ is the held-out query set for modality $m$, and $\hat z_{-q}$ is inferred without the query observation. Lower CQE indicates better recovery of unobserved intermediate measurements.

\paragraph{Velocity consistency.}
For method $\mathcal A$, let $\dot z_{\mathcal A}(\tau)$ denote its
instantaneous latent derivative. Its induced observation-space change is $\hat u_i^m=J_{G_m}(\bar z_{k(i,m)})\dot z_{\mathcal A}(\tau_i^m).$ We compare $\hat u_i^m$ with the timestamp-aware estimate $u_i^m$ using
\begin{equation}
\mathrm{FOE}
=
\frac{
\sum_{m,i}\xi_i^m\|\hat u_i^m-u_i^m\|_2^2
}{
\sum_{m,i}\xi_i^m\|u_i^m\|_2^2+\epsilon
},
\end{equation}
together with confidence-weighted cosine agreement (Vel.-Cos; Appendix~\ref{app:diagnostic_metrics}). {For a baseline, $G_m$ and $\bar z_{k(i,m)}$ are its own matched observation readout and latent state. For Neural CDE, $\dot z_{\mathcal A}$ is the learned controlled vector field evaluated at $\tau_i^m$. FOE compares induced changes in the same observation space rather than raw latent velocities, whose coordinates differ across models.}

\begin{figure*}
    \centering
    \includegraphics[width=1\linewidth]{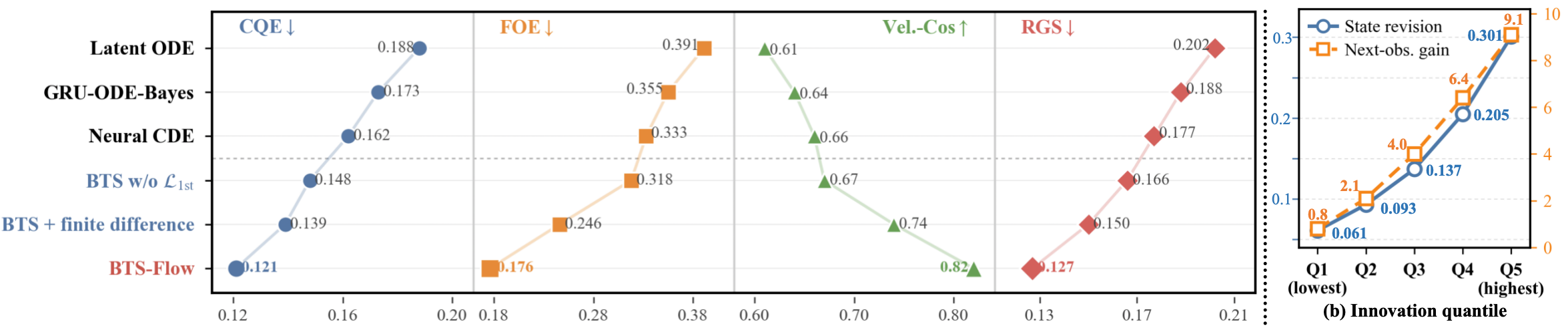}
    \caption{Continuous-time mechanism analysis on CMU-MOSI. (a) CQE evaluates held-out state inference, FOE and Vel.-Cos measure observation-space velocity consistency, and RGS measures observation-grid sensitivity. (b) State-revision magnitude and subsequent prediction gain across innovation quantiles. BTS-Flow yields more consistent continuous dynamics, while larger innovations induce stronger and more useful state corrections.}
    \label{fig:continuous_analysis}
\end{figure*}

As shown in Fig.~\ref{fig:continuous_analysis}(a), BTS-Flow achieves the
lowest CQE, FOE, and RGS and the highest Vel.-Cos. Compared with Neural CDE,
CQE decreases from $0.162$ to $0.121$ and FOE from $0.333$ to $0.176$,
while Vel.-Cos increases from $0.66$ to $0.82$. Removing
$\mathcal L_{\mathrm{1st}}$ or replacing the timestamp-aware derivative with
finite differences substantially weakens velocity consistency, confirming
that first-order supervision primarily constrains the temporal geometry of
the learned trajectory. {Because each method is read out through its own observation functions, Appendix~\ref{app:shared_interface} repeats the comparison through one frozen observation interface. BTS-Flow again has the lowest CQE and FOE and the highest Vel.-Cos ($0.127$, $0.190$ and $0.80$, against $0.155$, $0.273$ and $0.73$ for Neural CDE). Without ground-truth semantic trajectories in the benchmarks, these diagnostics measure temporal consistency in the modality observation spaces rather than recovery of the underlying semantic dynamics. On a synthetic system with known dynamics, first-order supervision lowers the normalized observation-space velocity error from $0.164$ to $0.073$ (Appendix~\ref{app:synthetic}).}

\textbf{Innovation-conditioned state revision.} We group event indices into five quantiles $Q$ by standardized innovation magnitude. Let $E_k^{\mathrm{upd}}$ and $E_k^{\mathrm{no}}$ denote one-step observation-prediction errors with and without the current update, respectively, evaluated against the same next observation. The relative gain is
\begin{equation}
\mathrm{NextGain}(Q)
=
100
\frac{
\sum_{k\in Q}
(E_k^{\mathrm{no}}-E_k^{\mathrm{upd}})
}{
\sum_{k\in Q}E_k^{\mathrm{no}}+\epsilon
}.
\end{equation}
Fig.~\ref{fig:continuous_analysis}(b) shows that larger innovations are
associated with stronger state revisions and larger subsequent prediction
gains. The gain increases from $0.8\%$ in the lowest quantile to $9.1\%$ in
the highest, indicating that the update operator uses unexpected evidence to perform predictive state correction.

\subsection{Numerical Stability and Hyperparameter Sensitivity}
\label{sec:Solver}

Fig.~\ref{fig:sampling_robustness+Solver}(b) shows stable BTS-Flow performance across standard integrators. Compared with RK4, Dopri5 changes RGS and CQE by only $0.001$ without improving Acc-2, while increasing average NFE/interval from $4.3$ to $6.3$. We therefore use RK4 by default for its accuracy-efficiency trade-off. Appendix~\ref{appendix:numerical_analysis} reports full solver comparisons and sensitivity to $\lambda_{\mathrm{1st}}$, $d_z$, and local polynomial order.

{\textbf{Efficiency.} BTS-Flow has $1.4$--$1.5\%$ more parameters than MulT and CaReFlow, and numerical integration makes its latency $1.31\times$ that of MulT, below $1.42\times$ for Neural CDE (Appendix~\ref{appendix:Efficiency Analysis}).}

\section{Conclusion}

We presented BTS-Flow, a state-observation formulation for temporally
heterogeneous multimodal sequences. The model separates continuous
latent propagation over chronological time from observation-driven
state correction, uses modality-specific observation functions to
retain heterogeneous representation geometries, and constrains
acoustic and visual dynamics through first-order observation-space
consistency. Across five multimodal benchmarks, BTS-Flow provides
competitive predictive performance, while controlled schedule
perturbations and held-out observation analyses show lower sensitivity
to temporal sparsification and stronger consistency with the modeled
continuous dynamics. These results support chronological latent-state
estimation as a useful inductive bias for multimodal temporal learning.
Important next steps include evaluating {BTS-Flow on independently acquired multimodal streams with native timestamps, where clock offsets, delays and event-triggered acquisition add timing variability,} and extending the deterministic estimator with explicit
uncertainty over latent states and observations.

\newpage
\appendix

\bibliography{main}
\bibliographystyle{icml2026}

%%%%%%%%%%%%%%%%%%%%%%%%%%%%%%%%%%%%%%%%%%%%%%%%%%%%%%%%%%%%%%%%%%%%%%%%%%%%%%%
%%%%%%%%%%%%%%%%%%%%%%%%%%%%%%%%%%%%%%%%%%%%%%%%%%%%%%%%%%%%%%%%%%%%%%%%%%%%%%%
% APPENDIX
%%%%%%%%%%%%%%%%%%%%%%%%%%%%%%%%%%%%%%%%%%%%%%%%%%%%%%%%%%%%%%%%%%%%%%%%%%%%%%%
%%%%%%%%%%%%%%%%%%%%%%%%%%%%%%%%%%%%%%%%%%%%%%%%%%%%%%%%%%%%%%%%%%%%%%%%%%%%%%%

\newpage
\appendix
\onecolumn

\section{Related Work}
\label{appendix:Related Work}

\subsection{Multimodal Representation and Temporal Interaction}

Multimodal understanding requires modeling both information shared across
modalities and information available only through individual observations.
Early methods primarily focused on designing explicit multimodal fusion
operators~\citep{TFN,LMF,MAG-BERT}. Subsequent work increasingly considered
temporal heterogeneity among modality streams. MulT~\citep{MULT} introduced
directional cross-modal attention that allows one modality to attend to
another across different temporal positions, enabling direct modeling of
unaligned multimodal sequences. MTAG~\citep{MTAG} represents multimodal
temporal relations through a heterogeneous modal-temporal graph, while
MEA~\citep{MEA} explicitly studies asynchronous multimodal sequence fusion
through modality-exclusive and modality-agnostic representations.

A complementary line of research focuses on the structure of multimodal
representations. MISA~\citep{misa} separates modality-invariant and
modality-specific components, while ConFEDE~\citep{confede} performs
contrastive feature decomposition. TSD~\citep{TSD} further organizes
multimodal information into structured semantic subspaces, and
DLF~\citep{DLF} studies task-oriented disentanglement with a
language-focused formulation. Other methods focus on preserving and
coordinating useful information rather than explicitly aligning complete
representations. MMIM~\citep{MMIM} employs hierarchical mutual-information
objectives, ITHP~\citep{ITHP} constructs neuro-inspired hierarchical
information pathways, and CLCR~\citep{CLCR} models collaborative
representations across semantic levels. Recent architectures additionally
explore adaptive temporal computation: MSAmba~\citep{Msamba} combines
state-space sequence modeling with cross-modal interaction, whereas
EMOE~\citep{EMOE} adjusts modality contributions through input-dependent
expert routing.

These methods substantially improve representations defined at observed
sequence positions. BTS-Flow addresses a complementary problem.
Representation factorization specifies what an observed feature should encode,
and cross-modal interaction specifies how observed features should exchange
information. Our formulation instead asks how heterogeneous observations
should be related to a separate task-relevant state whose temporal coordinate
is defined independently of their sampling grids. Accordingly, representation
decomposition in BTS-Flow serves as part of an observation model for a
behavioral-time latent process rather than as the final fused representation.

\subsection{Cross-Modal Alignment and Distribution Flow}

A broad line of multimodal research seeks to reduce or reorganize
representation discrepancy through invariant-specific modeling, contrastive
feature decomposition, and language-guided adaptive representations
~\citep{misa,confede,ALMT}. These methods improve the compatibility of
heterogeneous modality information before or during multimodal integration. CaReFlow~\citep{CaReFlow} is the most closely related flow-based multimodal
method. It reformulates cross-modal alignment as rectified-flow distribution
transport. For source and target modality representations $X_{m_1}$ and
$X_{m_2}$, the transport path is defined as
\begin{equation}
    X_{m_1,m_2}^{\tau}
    =
    (1-\tau)X_{m_1}
    +
    \tau X_{m_2},
    \qquad
    \tau\in[0,1],
\end{equation}
and a learned vector field transports representations along this path.
CaReFlow further introduces one-to-many pairing, adaptive relaxed alignment,
and cyclic flow to improve distribution coverage while preserving
modality-dependent information. The vector fields in CaReFlow and BTS-Flow act on different axes of the
problem. In CaReFlow, $\tau$ is a synthetic coordinate connecting two modality
distributions; the trajectory exists in representation-transport space. In
BTS-Flow, $t$ is the elapsed chronological time within one multimodal sample;
the trajectory describes a latent state associated with that sample.
Moreover, BTS-Flow does not transport all modalities into a designated target
distribution. Each modality retains its own observation function, and
cross-modal consistency is imposed through the latent process that explains
their temporal observations. Distribution compatibility and chronological
state evolution are therefore distinct and complementary modeling problems.

\subsection{Continuous-Time Representation Learning}

Neural ODEs~\citep{neuralode} replace discrete hidden-state transformations
with a learnable differential equation and obtain states through numerical
integration. Latent ODEs and ODE-RNNs~\citep{ODE-RNN} extend this formulation
to observations separated by arbitrary temporal intervals. GRU-ODE-Bayes
~\citep{GRU-ODE-Bayes} combines continuous latent evolution with discrete
Bayesian updates when sporadic observations become available. Neural CDEs
~\citep{neuralcde} instead formulate irregular and partially observed
sequences as continuously controlled dynamical systems. ContiFormer
~\citep{contiformer} further extends attention-based relation modeling to
continuous time. Together, these methods establish important generic
baselines for any claim concerning continuous-time or sampling-grid-independent
sequence representations. Unlike Neural CDEs that use the observed path itself as the driving signal, BTS-Flow treats each modality as a heterogeneous observation process of a latent state. 

Continuous dynamics have also been introduced into structured multimodal
models. DGODE~\citep{DGODE}, for example, applies graph Neural ODE evolution to
multimodal conversational representations. In predictive world modeling,
ODEWorld~\citep{ODEWorld} models a latent velocity field over physical time and
constructs direct first-order latent-dynamics supervision through
Jacobian-vector products. {In BTS-Flow,} the transition dynamics are independent of the sampling schedule, while modality-specific observations only provide state corrections when available.

BTS-Flow builds upon continuous-time representation learning,
but differs in how heterogeneous modalities are incorporated into
the latent state formulation. The distinction lies in the observation structure imposed on the continuous state: different modalities retain separate observation functions and private factors, asynchronously arriving observations correct a continuously propagated task state, and first-order supervision is imposed through the differential of each modality-specific observation function. BTS-Flow preserves modality-specific observation geometries
while coordinating their temporal evolution through a shared latent state.

Recent world models and latent state-space models also study hidden
state evolution from partial observations. However, existing approaches
primarily focus on single-agent physical environments, while BTS-Flow
investigates heterogeneous multimodal observations with modality-specific
observation geometries.

\FloatBarrier
\subsection{\texorpdfstring{{Positioning against the Closest Methods}}{Positioning against the Closest Methods}}
\label{app:positioning}

{Table~\ref{tab:positioning} lists the research objective and the established mechanism of the seven methods closest to BTS-Flow, and how BTS-Flow differs from each. Shared--private decomposition, continuous propagation with observation-time updates, and first-order supervision of latent dynamics each have precedents among them. BTS-Flow couples these mechanisms for heterogeneous multimodal state estimation: modality-specific observation functions keep each modality's representation geometry, innovation-based correction revises a continuously propagated task state, and a first-order constraint requires one shared latent velocity to explain the changes observed in each acoustic and visual observation space.}

\begin{table}[!htbp]
\revcolor
\centering
\small
\caption{Objectives and mechanisms of the methods closest to BTS-Flow.}
\label{tab:positioning}
\renewcommand{\arraystretch}{1.12}
\setlength{\tabcolsep}{4pt}
\begin{tabular}{@{}>{\raggedright\arraybackslash}p{0.15\textwidth}>{\raggedright\arraybackslash}p{0.15\textwidth}>{\raggedright\arraybackslash}p{0.285\textwidth}>{\raggedright\arraybackslash}p{0.345\textwidth}@{}}
\toprule
Method & Objective & Established mechanism & Difference from BTS-Flow \\
\midrule
MISA\newline\citep{misa} & Multimodal representation learning & Modality-invariant and modality-specific subspaces with distribution alignment, orthogonality and reconstruction objectives & Learns representations for subsequent fusion rather than estimating a chronological latent state from modality-specific observations \\
DMD\newline\citep{dmd} & Emotion representation and knowledge transfer & Modality-irrelevant and modality-exclusive decomposition with adaptive graph-based cross-modal distillation & Coordinates feature-level knowledge transfer rather than observation-time state estimation and temporal dynamics \\
Latent ODE\newline\citep{ODE-RNN} & Irregularly sampled time series & Continuous latent dynamics with ODE-RNN inference & Models irregular temporal evolution without modality-specific observation functions or differential constraints across observation spaces \\
GRU-ODE-Bayes\newline\citep{GRU-ODE-Bayes} & Sporadically observed time series & Continuous-time GRU evolution with Bayesian updates at observations & Establishes propagation with observation-driven updates; BTS-Flow specializes the correction to heterogeneous observation spaces and constrains the changes they induce \\
Neural CDE\newline\citep{neuralcde} & Partially observed, irregular time series & Hidden-state evolution driven by an interpolated observation path & Uses observations as a continuous control signal, whereas BTS-Flow separates latent propagation from innovation-based updates and observation-space differential consistency \\
ODEWorld\newline\citep{ODEWorld} & Continuous-time physical world modeling & Physical-time latent velocity field with first-order supervision through Jacobian--vector products & Supervises the velocity of an encoded physical-state trajectory, whereas BTS-Flow constrains the pushforward of one shared latent velocity in several heterogeneous observation spaces \\
CaReFlow\newline\citep{CaReFlow} & Cross-modal distribution alignment & One-to-many rectified-flow transport, adaptive relaxed alignment and cyclic reconstruction & Transports modality distributions along a constructed flow coordinate, whereas BTS-Flow evolves a task-relevant state over the chronological time of each sample \\
\bottomrule
\end{tabular}
\end{table}

% =========================================================
\section{Experimental Setup}
\label{app:implementation}
% =========================================================

\paragraph{Benchmarks and metrics.}
We evaluate BTS-Flow on five multimodal benchmarks following the
feature and task protocols used by CaReFlow: CMU-MOSI~\citep{Cmu-mosi}, CMU-MOSEI~\citep{Cmu-mosei}, and CH-SIMS-v2~\citep{CH-SIMS} for Multimodal Sentiment Analysis, UR-FUNNY~\citep{URFUNNY} for Humor Detection, and MUStARD~\citep{MUStARD} for Sarcasm Detection. The first three evaluate the method across English and Chinese sentiment settings, whereas the latter two test whether the same temporal state-estimation formulation transfers to context-punchline reasoning without task-specific changes to the core model. {CH-SIMS-v2, UR-FUNNY and MUStARD test transfer across languages, feature distributions and tasks.}

For CMU-MOSI and CMU-MOSEI, we report seven-class accuracy (Acc-7), binary
accuracy (Acc-2), weighted F1, mean absolute error (MAE), and Pearson
correlation (Corr). For CH-SIMS-v2, we report five-class accuracy (Acc-5),
Acc-2, F1, MAE, and Corr. Following CaReFlow, we report binary accuracy for
UR-FUNNY and MUStARD. Higher values are better for accuracy, F1, and Corr,
whereas lower MAE is better.

\paragraph{{Input protocol and timestamps.}}
{For the standard CMU-MOSI and CMU-MOSEI experiments we follow the word-aligned feature protocol adopted by CaReFlow. Transcripts are manually checked before temporal alignment, and forced alignment returns the speech interval $[t_j^{\mathrm{start}},t_j^{\mathrm{end}}]$ of each word $j$. The linguistic event timestamp is the aligned end time, $t_j^l=t_j^{\mathrm{end}}$, so linguistic timestamps come from the temporal boundaries of the spoken words rather than from token indices. Acoustic and visual frame-level features falling within $[t_j^{\mathrm{start}},t_j^{\mathrm{end}}]$ are aggregated into word-level representations. Table~\ref{tab:sampling} lists the nominal extraction rates of the acoustic and visual streams. These rates describe the frame-level streams before word-level aggregation, not the effective observation rates of the word-aligned inputs. All timestamps share the utterance-level origin $t_0$ and are rescaled by the training-set scale $T_s$ (Sec.~\ref{sec:method}).}
% Open item: interval statistics of the language events differ between the replies to
% K73h (2/4)-I and U162 (1/3)-I; add them here once the first author has confirmed them.

\begin{table}[!htbp]
\revcolor
\centering
\small
\caption{Nominal feature-extraction rates on CMU-MOSI and CMU-MOSEI, before word-level aggregation.}
\label{tab:sampling}
\begin{tabular}{llcc}
\toprule
Dataset & Modality & Rate & Nominal interval \\
\midrule
CMU-MOSI & Acoustic & 12.5 Hz & 0.0800 s \\
 & Visual & 15 Hz & 0.0667 s \\
 & Language & event-based & forced-aligned word ends \\
\midrule
CMU-MOSEI & Acoustic & 20 Hz & 0.0500 s \\
 & Visual & 15 Hz & 0.0667 s \\
 & Language & event-based & forced-aligned word ends \\
\bottomrule
\end{tabular}
\end{table}

\paragraph{Comparison protocol.}
For standard benchmark comparisons, previously published values are retained
only when their data and feature protocols match ours. Because such entries do
not provide seed-level distributions, we treat them as descriptive reference
points rather than using them for significance claims. For the continuous-time
baselines most directly related to BTS-Flow, we reimplement all methods under a
matched protocol with identical unimodal inputs, latent dimensionality,
prediction head, training split, and tuning budget, and report five-seed
mean$\pm$standard deviation.

\paragraph{Matched architecture.}
All controlled comparisons use the same unimodal inputs and downstream
two-layer MLP predictor. BTS-Flow uses a latent dimension of
$d_z=128$. The state-related encoder $S_m$, private encoder $P_m$,
observation function $G_m$, initial-state estimator $I_\phi$, and
innovation updater $U_\psi$ are implemented as lightweight two-layer
networks with hidden width 128. Simultaneously arriving observations are
combined through permutation-invariant set aggregation with learned
modality embeddings.

\paragraph{Continuous-time implementation.}
Chronological timestamps are rescaled by a single training-set time scale
$T_s$ shared by all samples. We do not independently normalize each sample to
$[0,1]$, because doing so removes absolute differences in temporal rate.

Unless otherwise stated, latent propagation is evaluated using fixed-step
RK4. The influence of solver choice is analyzed separately in
Sec.~\ref{sec:Solver}. Acoustic and visual derivatives are
estimated using second-order local polynomial regression over five adjacent
observations. The polynomial design matrix uses the actual timestamp
differences. The derivative confidence weight is
$\xi_i^m=\exp(-\kappa\varepsilon_i^m)$ with $\kappa=5$.

\paragraph{Optimization.}
All newly trained configurations use AdamW with an initial learning rate of
$1\times10^{-4}$, weight decay $1\times10^{-5}$, batch size 32, gradient
clipping at 1.0, and at most 50 epochs. Early stopping with patience 8 is
performed on the validation split. The default loss weights are
\[
\lambda_{\mathrm{rec}}=0.1,\quad
\lambda_{\mathrm{sep}}=0.01,\quad
\lambda_{\mathrm{obs}}=1.0,\quad
\lambda_{\mathrm{1st}}=0.1.
\]
All hyperparameters are selected using the validation set only.

\section{Model Zoo}

We compare BTS-Flow against representative multimodal methods spanning
representation decomposition, self-supervised learning, pretrained
multimodal adaptation, information-theoretic fusion, dynamic modality
modeling, causal fusion, and flow-based alignment.

\paragraph{Representation-oriented methods.}
MISA~\citep{misa} decomposes each modality into modality-invariant and
modality-specific subspaces, aiming to preserve both cross-modal commonality
and modality-dependent information.
Self-MM~\citep{self-mm} introduces self-supervised unimodal label generation
and jointly optimizes unimodal and multimodal objectives to improve
modality-specific representation learning.
DMD~\citep{dmd} decouples modality representations into shared and exclusive
components and performs adaptive cross-modal knowledge distillation within
the resulting subspaces.
MMIM~\citep{MMIM} preserves task-relevant multimodal information through
hierarchical mutual-information maximization between unimodal inputs and
fused representations.
DLF~\citep{DLF} further separates modality-shared and modality-specific
information and constructs a language-focused representation using
complementary non-linguistic cues.
CLCR~\citep{CLCR} explicitly organizes multimodal representations into
multiple semantic levels and constrains cross-modal exchange according to
their hierarchical semantic structure.

\paragraph{Adaptive and pretrained multimodal methods.}
MAG-BERT~\citep{MAG-BERT} augments pretrained language representations with a
multimodal adaptation gate conditioned on acoustic and visual information.
ITHP~\citep{ITHP} adopts an information-bottleneck perspective and constructs
a hierarchical information pathway to retain compact task-relevant multimodal
representations.
EMOE~\citep{EMOE} employs modality-specific experts and sample-dependent
routing to dynamically adjust modality contributions while preserving
unimodal predictive information.
KuDA~\citep{KuDA} uses sentiment knowledge to dynamically identify the
dominant modality and adapt modality contributions during fusion.
DEVA~\citep{DEVA} converts acoustic and visual affective cues into textual
descriptions and progressively incorporates them into text-centered
multimodal representations.

\paragraph{Causal and flow-based fusion.}
AtCAF~\citep{AtCAF} introduces causality-aware text debiasing and
counterfactual cross-modal attention to reduce spurious correlations during
multimodal fusion.
CaReFlow~\citep{CaReFlow}, our primary baseline, formulates modality
discrepancy as rectified-flow distribution transport and introduces
one-to-many mapping, adaptive relaxed alignment, and cyclic flow to improve
cross-modal distribution alignment while retaining modality-specific
information.

These baselines provide complementary reference points for BTS-Flow.
Importantly, CaReFlow is the closest flow-based competitor, whereas the
remaining methods mainly operate on observed modality representations,
representation distributions, or discrete sequence states. BTS-Flow instead
models heterogeneous modality observations as measurements of a latent state
defined over chronological time.

% =========================================================
\section{Numerical Stability and Hyperparameter Sensitivity}
\label{appendix:numerical_analysis}
% =========================================================

We examine whether the behavior of BTS-Flow is robust to numerical
integration choices rather than being tied to a particular solver. For this
analysis, we keep the RK4-trained checkpoints fixed and replace only the
inference-time integrator. All fixed-step solvers use the same integration
partition, while the adaptive solver uses fixed error tolerances across all
samples. We additionally examine sensitivity to the first-order supervision
weight, latent-state dimensionality, and local polynomial order. Each
hyperparameter configuration is trained independently under the same
optimization protocol, with all remaining settings fixed.

\begin{table*}[t]
\centering
\small
\setlength{\tabcolsep}{3.5pt}
\renewcommand{\arraystretch}{1.2}
\caption{Sensitivity to BTS-Flow-specific hyperparameters on CMU-MOSI. For the derivative-estimator comparison, confidence weights are kept fixed to isolate the effect of the derivative target.}
\label{tab:hyper}
\begin{tabular}{c|ccccc|ccc|ccc}
\midrule

\multirow{2}{*}{Setting}
&
\multicolumn{5}{c|}{First-order weight $\lambda_{\mathrm{1st}}$}
&
\multicolumn{3}{c|}{Latent dimension $d_z$}
&
\multicolumn{3}{c}{Derivative estimator ($|\mathcal W|=5$)}
\\

&
0
& 0.05
& 0.10
& 0.20
& 0.50
&
64
& 128
& 256
&
Linear
& Quadratic
& Cubic
\\

\midrule
\midrule

Acc-2(\%)
&
90.1
& 90.3
& \textbf{90.4}
& 90.3
& 90.0
&
90.1
& \textbf{90.4}
& \textbf{90.4}
&
90.2
& \textbf{90.4}
& 90.3
\\

RGS$\downarrow$
&
0.166
& 0.139
& \textbf{0.127}
& 0.129
& 0.143
&
0.139
& 0.127
& \textbf{0.126}
&
0.142
& \textbf{0.127}
& 0.130
\\

\bottomrule
\end{tabular}

\end{table*}

Fig.~\ref{fig:sampling_robustness+Solver}(b) shows that the performance of BTS-Flow is stable
across standard numerical integrators. Lower-order solvers introduce moderate
degradation in both task performance and temporal consistency, whereas RK4
and Dopri5 yield nearly identical results. In particular, Dopri5 changes RGS
and CQE by only $0.001$ relative to RK4 without improving Acc-2, while
requiring $6.3$ versus $4.3$ vector-field evaluations per propagation
interval. We therefore use RK4 as the default solver, which provides a
favorable trade-off between numerical accuracy and computational cost. These
results indicate that the reported behavior is not specific to a single
integration scheme, although the comparison is not intended as an
equal-compute evaluation of solver order.

Table~\ref{tab:hyper} further shows that BTS-Flow is stable over a practical
range of model-specific hyperparameters. Removing first-order supervision
increases RGS from $0.127$ to $0.166$, while its effect on Acc-2 is
comparatively smaller, consistent with its role in constraining temporal
dynamics rather than directly increasing classifier capacity. Performance
remains similar for $\lambda_{\mathrm{1st}}\in[0.05,0.20]$, indicating that
the method does not depend on a narrowly tuned loss weight. Increasing
$d_z$ from $64$ to $128$ improves both Acc-2 and RGS, whereas further
increasing it to $256$ yields no additional Acc-2 gain and only a marginal
change in RGS; we therefore retain $d_z=128$ as the default. Finally,
quadratic local regression performs better than a linear estimator, while a
cubic fit provides no further improvement, supporting the use of a
low-order local model for timestamp-aware derivative estimation.

% =========================================================
\section{Efficiency Analysis}
\label{appendix:Efficiency Analysis}
% =========================================================

We examine whether the temporal gains can be explained by additional
model capacity or substantially increased numerical computation. Because
continuous-time methods incur solver-dependent computation, parameter count
alone is insufficient; we report both model size and inference overhead. The purpose of Table~\ref{tab:efficiency} is not to claim that continuous
state estimation is computationally free. Rather, it determines whether the
observed temporal consistency is obtained with a moderate and transparent
solver overhead rather than through a substantially larger network. Together
with Fig.~\ref{fig:sampling_robustness+Solver}(b), this separates the representational contribution of BTS-Flow from numerical computation.

\begin{table}[t]
\centering
\caption{Efficiency under the matched CMU-MOSI setting. Published parameter counts for MulT and CaReFlow follow the CaReFlow comparison.}
\label{tab:efficiency}
\setlength{\tabcolsep}{3.5pt}
\renewcommand{\arraystretch}{1.1}
\begin{tabular}{l|cccc}
\toprule
Method &
Params (M)&
Rel. latency &
Peak mem. (GB) &
Acc-2 \\
\midrule
\midrule
MulT
& 185.51 & 1.00 & 3.04 & 88.1 \\

CaReFlow
& 185.38 & 1.08 & 3.21 & 89.8 \\

Neural CDE
& 186.40 & 1.42 & 3.55 & 89.5 \\

BTS-Flow
& 188.10 & 1.31 & 3.48 & \textbf{90.4} \\
\bottomrule
\end{tabular}
\end{table}

\section{Definitions of Diagnostic Metrics}
\label{app:diagnostic_metrics}

For observation-grid sensitivity, we evaluate the same $N$ test samples under
$L\geq 2$ schedules with matched observation budgets and temporal coverage,
holding model parameters and linguistic observations fixed. Let $r_n^{(g)}$
be the sequence representation supplied to the prediction head for sample $n$
under schedule $g$, and let $\hat y_n^{(g)}$ be its continuous sentiment score
before discretization. For BTS-Flow, $r_n^{(g)}$ is the output of the temporal
readout $\mathcal R$. The matrix $R^{(g)}$ stacks these representations as rows
in the same sample order for every schedule.

\paragraph{Representation-grid sensitivity (RGS).}
We compare schedules within each model using linear centered kernel alignment
(CKA). Let $\widetilde R^{(g)}=HR^{(g)}$, where
$H=I_N-\frac{1}{N}\mathbf 1\mathbf 1^\top$ centers each feature across samples.
We compute
\begin{equation}
\operatorname{CKA}(R^{(g)},R^{(h)})
=
\frac{\| (\widetilde R^{(g)})^\top\widetilde R^{(h)}\|_F^2}
{\max\!\left(
\| (\widetilde R^{(g)})^\top\widetilde R^{(g)}\|_F
\| (\widetilde R^{(h)})^\top\widetilde R^{(h)}\|_F,
\epsilon\right)},
\label{eq:diagnostic_cka}
\end{equation}
and define RGS as one minus the mean similarity over unordered schedule pairs:
\begin{equation}
\mathrm{RGS}
=1-\frac{2}{L(L-1)}\sum_{g<h}
\operatorname{CKA}(R^{(g)},R^{(h)}).
\label{eq:diagnostic_rgs}
\end{equation}

\paragraph{Prediction-grid sensitivity (PGS).}
We measure the mean absolute shift in continuous predictions, in the original
sentiment-score units:
\begin{equation}
\mathrm{PGS}
=\frac{2}{NL(L-1)}\sum_{g<h}\sum_{n=1}^{N}
\left|\hat y_n^{(g)}-\hat y_n^{(h)}\right|.
\label{eq:diagnostic_pgs}
\end{equation}

\paragraph{Velocity cosine agreement (Vel.-Cos).}
We use the same predicted changes $\hat u_i^m$, estimated changes $u_i^m$,
and confidence weights $\xi_i^m$ as the FOE evaluation in
Sec.~\ref{sec:mechanism_analysis}. With $\mathcal M_c=\{a,v\}$, we define
\begin{equation}
\begin{aligned}
c_\epsilon(a,b)
&=\frac{a^\top b}
{\max(\|a\|_2,\epsilon)\max(\|b\|_2,\epsilon)},\\
\mathrm{Vel.\!\text{-}\!Cos}
&=\frac{\sum_{m\in\mathcal M_c}\sum_i
\xi_i^m c_\epsilon(\hat u_i^m,u_i^m)}
{\max\!\left(\sum_{m\in\mathcal M_c}\sum_i\xi_i^m,\epsilon\right)}.
\end{aligned}
\label{eq:diagnostic_velcos}
\end{equation}
The sums include all valid acoustic and visual observations in the evaluation
set, with sample indices suppressed. Linguistic observations do not enter
this derivative metric. Here $\epsilon>0$ is a numerical stabilizer.

\paragraph{{FOE for baselines.}}
{FOE compares induced changes in observation space rather than raw latent velocities, because latent coordinates need not coincide across models. For method $\mathcal A$ with latent state estimate $\bar z^{\mathcal A}$ and matched modality-specific observation readout $G_m^{\mathcal A}$, the induced change is $\hat u_i^{m,\mathcal A}=J_{G_m^{\mathcal A}}(\bar z^{\mathcal A}_{k(i,m)})\,\dot z_{\mathcal A}(\tau_i^m)$, and FOE$(\mathcal A)$ is the FOE of Sec.~\ref{sec:mechanism_analysis} with $\hat u_i^m$ replaced by $\hat u_i^{m,\mathcal A}$. The reference changes and weights are shared by all methods: $\dot h_i^m$ is the timestamp-aware second-order local polynomial derivative over five adjacent observations, $u_i^m=J_{S_m}(h_i^m)\dot h_i^m$, and $\xi_i^m$ is the confidence weight from the fitting residual. For Neural CDE, $\dot z_{\mathcal A}$ is the learned controlled vector field evaluated at the chronological timestamp $\tau_i^m$.}

\FloatBarrier
\section{\texorpdfstring{{Additional Experiments}}{Additional Experiments}}
\label{app:additional}

\subsection{\texorpdfstring{{Information in the State and Private Branches}}{Information in the State and Private Branches}}
\label{app:probe}

{The private factor feeds only the reconstruction decoder (Sec.~\ref{sec:hetero_obs}), so a collapse of the state branch would leave the task head without label information. To test whether the state-related observations retain it, we freeze the trained encoders and fit linear probes on the two branches separately. For each modality, the observed features are pooled by masked temporal averaging, and the three modality representations are concatenated. Both probes use identical linear classifiers, training labels, validation protocol and five random seeds. We also report the effective rank of each representation.}

\begin{table}[!htbp]
\revcolor
\centering
\small
\caption{Linear probes on frozen state-related and private representations (five seeds).}
\label{tab:probe}
\begin{tabular}{llcc}
\toprule
Dataset & Representation & Linear-probe Acc-2 (\%) $\uparrow$ & Effective rank \\
\midrule
CMU-MOSI & State-only & $86.8\pm0.3$ & 52.4 \\
 & Private-only & $78.5\pm0.4$ & 70.1 \\
\midrule
CH-SIMS-v2 & State-only & $79.6\pm0.4$ & 48.7 \\
 & Private-only & $72.0\pm0.5$ & 66.3 \\
\bottomrule
\end{tabular}
\end{table}

{The state-only representations exceed the private-only representations by $8.3$ and $7.6$ points on CMU-MOSI and CH-SIMS-v2. Their effective ranks stay far from zero, so the state branch keeps non-trivial variation across samples rather than collapsing to constant features. The higher effective rank of the private branch fits its role of keeping diverse modality-dependent reconstruction residuals. In Table~\ref{tab:ablation}, removing the private factor lowers Acc-2 by $0.3$ points on both datasets, whereas removing the innovation update lowers it by $0.8$ and $1.0$ points. Although the objectives do not formally exclude collapse, these results show empirically that the state branch retains more linearly decodable label information than the private branch.}

\FloatBarrier
\subsection{\texorpdfstring{{First-Order Supervision on a System with Known Dynamics}}{First-Order Supervision on a System with Known Dynamics}}
\label{app:synthetic}

{The benchmarks provide no ground-truth velocities, so we test first-order supervision on a synthetic system whose dynamics and observation functions are known. The latent process is two-dimensional with time-dependent forcing,
\begin{equation}
\dot z_1=-0.35z_1+0.55z_2+0.25\sin(1.3t),\qquad
\dot z_2=-0.30z_1-0.45z_2+0.20\cos(0.7t),
\end{equation}
and two modalities observe it through different nonlinear functions,
\begin{equation}
G_a(z)=\begin{bmatrix}z_1+0.25z_2^2\\ z_2+0.15\sin(z_1)\end{bmatrix},\qquad
G_v(z)=\begin{bmatrix}z_1^2+0.20z_2\\ \sin(z_1)+z_2\end{bmatrix}.
\end{equation}
Acoustic and visual observations are generated on independently sampled temporal grids with additive Gaussian noise. The ground-truth observation-space derivative $u_i^{m,\star}=J_{G_m}(z^\star(t_i^m))\,v^\star(z^\star(t_i^m),t_i^m)$ is used only for evaluation, never as a training target. We compare four configurations with identical observations and optimization budgets: BTS-Flow without $\mathcal L_{\mathrm{1st}}$, BTS-Flow with timestamp-aware finite-difference targets, BTS-Flow with one observation function shared by both modalities, and the full model. We report the normalized observation-space velocity error
\begin{equation}
\frac{\sum_{m,i}\|\hat u_i^m-u_i^{m,\star}\|_2^2}{\sum_{m,i}\|u_i^{m,\star}\|_2^2+\epsilon},
\end{equation}
the velocity cosine agreement, and the reconstruction error of held-out observations.}

\begin{table}[!htbp]
\revcolor
\centering
\small
\caption{First-order supervision on a synthetic system with known dynamics (mean $\pm$ standard deviation). The velocity error is the normalized observation-space error defined above.}
\label{tab:synthetic}
\begin{tabular}{lccc}
\toprule
Configuration & Velocity error $\downarrow$ & Velocity cosine $\uparrow$ & Held-out reconstruction error $\downarrow$ \\
\midrule
\textit{w/o} $\mathcal L_{\mathrm{1st}}$ & $0.164\pm0.010$ & $0.916\pm0.007$ & $0.021\pm0.001$ \\
Finite-difference targets & $0.121\pm0.008$ & $0.943\pm0.006$ & $0.018\pm0.001$ \\
Shared observation function & $0.205\pm0.012$ & $0.889\pm0.009$ & $0.027\pm0.002$ \\
\textbf{Full BTS-Flow} & $\mathbf{0.073\pm0.005}$ & $\mathbf{0.980\pm0.003}$ & $\mathbf{0.013\pm0.001}$ \\
\bottomrule
\end{tabular}
\end{table}

{The full model lowers the velocity error from $0.164$ without first-order supervision to $0.073$ and raises the cosine agreement from $0.916$ to $0.980$. Finite-difference targets recover part of this gain. One shared observation function gives the largest velocity error, suggesting that a single observation geometry for heterogeneous modalities can hamper recovery of their distinct temporal changes. Velocity is compared in observation space rather than between learned and true latent velocities, which avoids imposing a coordinate correspondence between the learned and the true latent spaces.}

\FloatBarrier
\subsection{\texorpdfstring{{Temporal Diagnostics under a Shared Observation Interface}}{Temporal Diagnostics under a Shared Observation Interface}}
\label{app:shared_interface}

{In Fig.~\ref{fig:continuous_analysis}(a), each method is evaluated through its own learned readout, so differences in how well each readout fits could affect CQE and velocity consistency. We therefore repeat the comparison with one observation interface that is fitted on the training split and then frozen for all temporal models. It consists of shared modality feature encoders $F_m$, state-related projections $S_m$ and observation decoders $G_m$, defined on a common reference latent coordinate. All temporal models are trained and evaluated against this interface, and no method-specific decoder adaptation is allowed. The derivative targets are computed once and shared: $\dot h_i^m=\beta_{i,1}^{m*}$ comes from the second-order local polynomial over five adjacent observations and their timestamps, $u_i^m=J_{S_m}(h_i^m)\dot h_i^m$, and the weights $\xi_i^m$ stay fixed. For CQE, the same held-out observations are removed before temporal inference and used only as targets. For FOE and Vel.-Cos, all methods use the same observation functions, derivative targets and evaluation locations.}

\begin{table}[!htbp]
\revcolor
\centering
\small
\caption{Temporal diagnostics under one frozen observation interface shared by all methods (mean $\pm$ standard deviation).}
\label{tab:shared_interface}
\begin{tabular}{lccc}
\toprule
Method & CQE $\downarrow$ & FOE $\downarrow$ & Vel.-Cos $\uparrow$ \\
\midrule
Latent ODE & $0.169\pm0.006$ & $0.309\pm0.012$ & $0.68\pm0.02$ \\
GRU-ODE-Bayes & $0.163\pm0.005$ & $0.291\pm0.011$ & $0.70\pm0.02$ \\
Neural CDE & $0.155\pm0.005$ & $0.273\pm0.010$ & $0.73\pm0.02$ \\
\textbf{BTS-Flow} & $\mathbf{0.127\pm0.004}$ & $\mathbf{0.190\pm0.008}$ & $\mathbf{0.80\pm0.01}$ \\
\bottomrule
\end{tabular}
\end{table}

{BTS-Flow keeps the lowest CQE and FOE and the highest Vel.-Cos under the common interface, so the ranking of the four methods in Fig.~\ref{fig:continuous_analysis}(a) is unchanged under a common interface, although the margins are smaller. These diagnostics assess temporal consistency in observation space, not recovery of ground-truth semantic velocities.}

\ifrevSparsCT
\FloatBarrier
\subsection{\texorpdfstring{{Sparsification with Continuous-Time Baselines}}{Sparsification with Continuous-Time Baselines}}
\label{app:sparsification_ct}

{MulT and CaReFlow do not consume the original observation timestamps, so the comparison in Sec.~\ref{sec:sampling_robustness} measures task-level robustness to input removal rather than isolating timestamp-aware modeling. We therefore extend the CMU-MOSI sparsification experiment to Latent ODE, GRU-ODE-Bayes and Neural CDE, which model continuous-time evolution or observation-driven dynamics. All methods are trained with full acoustic and visual observations. At test time, $r\in\{100\%,75\%,50\%,25\%\}$ of the acoustic and visual observations are retained with identical stratified masks, while linguistic events and the original timestamps of all remaining observations are kept. No model is retrained or adapted to a sparsification rate.}

\begin{table}[!htbp]
\revcolor
\centering
\small
\caption{Acc-2 (\%) on CMU-MOSI with all and with $25\%$ of the acoustic and visual observations kept at test time. $\mathrm{Drop}_{25}$ is the decrease. Fig.~\ref{fig:sampling_robustness+Solver}(a) shows the intermediate rates for MulT, CaReFlow, BTS-Discrete and BTS-Flow.}
\label{tab:sparsification_ct}
\begin{tabular}{lccc}
\toprule
Method & $100\%$ & $25\%$ & $\mathrm{Drop}_{25}\downarrow$ \\
\midrule
MulT & 88.1 & 80.6 & 7.5 \\
CaReFlow & 89.8 & 82.9 & 6.9 \\
Latent ODE & 88.6 & 82.0 & 6.6 \\
GRU-ODE-Bayes & 89.0 & 83.6 & 5.4 \\
Neural CDE & 89.5 & 84.2 & 5.3 \\
BTS-Discrete & 89.7 & 84.7 & 5.0 \\
\textbf{BTS-Flow} & \textbf{90.4} & \textbf{86.6} & \textbf{3.8} \\
\bottomrule
\end{tabular}
\end{table}

{BTS-Flow degrades least as acoustic and visual observations become sparse. Its $\mathrm{Drop}_{25}$ is $3.8$ points, against $5.3$ to $6.6$ for the continuous-time baselines and $6.9$ to $7.5$ for MulT and CaReFlow. At $25\%$ density it exceeds Neural CDE by $2.4$ points and GRU-ODE-Bayes by $3.0$ points. The gap between BTS-Flow and BTS-Discrete grows from $0.7$ points with full observations to $1.9$ points at $25\%$, so continuous propagation becomes more useful as inter-observation intervals grow.}
\fi

\ifrevControlled
\FloatBarrier
\subsection{\texorpdfstring{{Re-runs under One Implementation}}{Re-runs under One Implementation}}
\label{app:controlled}

{Table~\ref{tab:main_results} takes CaReFlow and several other baselines from published reports, and the continuous-time baselines are not in it. We therefore rerun CaReFlow, Latent ODE and Neural CDE in one framework. All methods use identical official splits, unimodal input features, preprocessing and downstream evaluation, with $d_z=128$ and a two-layer MLP prediction head. Each method keeps its own architecture and learning objective. All runs follow a budget of at most 50 epochs, validation-based early stopping with patience 8 and equal hyperparameter-search budgets, with the same five random seeds and the same metric implementation on identical test samples. The CaReFlow reimplementation is checked against its reported evaluation protocol before use.}

\begin{table}[!htbp]
\revcolor
\centering
\small
\caption{Re-runs under one implementation (five seeds).}
\label{tab:controlled}
\begin{tabular}{lcccc}
\toprule
Method & MOSI Acc-2 $\uparrow$ & MOSI MAE $\downarrow$ & MOSEI Acc-2 $\uparrow$ & MOSEI MAE $\downarrow$ \\
\midrule
Latent ODE & $87.2\pm0.4$ & $0.657\pm0.012$ & $85.4\pm0.4$ & $0.555\pm0.010$ \\
Neural CDE & $88.5\pm0.3$ & $0.635\pm0.009$ & $86.7\pm0.3$ & $0.528\pm0.008$ \\
CaReFlow & $89.7\pm0.2$ & $0.618\pm0.006$ & $87.8\pm0.2$ & $0.507\pm0.005$ \\
\textbf{BTS-Flow} & $\mathbf{90.4\pm0.14}$ & $\mathbf{0.604\pm0.005}$ & $\mathbf{88.4\pm0.08}$ & $\mathbf{0.496\pm0.003}$ \\
\bottomrule
\end{tabular}
\end{table}

{BTS-Flow is the strongest of the re-run methods on both datasets. Against CaReFlow it gains $0.7$ and $0.6$ Acc-2 points on CMU-MOSI and CMU-MOSEI and lowers MAE by $0.014$ and $0.011$.}
\fi

\end{document}